\documentclass[letterpaper, 10 pt, conference]{ieeeconf}

\IEEEoverridecommandlockouts

\usepackage{graphics}
\usepackage{epsfig}
\usepackage{times}
\usepackage{amsmath}
\usepackage{amssymb}

\usepackage{xargs}
\usepackage{colortbl}
\usepackage{xcolor}
\usepackage[colorinlistoftodos,prependcaption,textsize=tiny]{todonotes}
\usepackage{amsfonts}
\usepackage{graphicx}
\usepackage{booktabs}
\usepackage{multicol}
\usepackage{multirow}
\usepackage{float}
\usepackage{arydshln}
\usepackage[table]{xcolor}
\usepackage{array}
\newcolumntype{C}{c}
\newcolumntype{L}{l}

\newcommand{\best}[1]{\textbf{#1}}

\newcommandx{\Zibin}[2][1=]{\todo[inline,linecolor=blue,backgroundcolor=blue!25,bordercolor=blue,#1]{#2}}
\newcommandx{\Sen}[2][1=]{\todo[inline,linecolor=red,backgroundcolor=red!25,bordercolor=red,#1]{#2}}

\title{\LARGE \bf
 Uncertainty-Guided Path Planning for Robust Underwater Localization
}

\author{Zibin Lin, Shida Xu, Jingqi Jiang, Sen Wang%
\thanks{The authors are with the Sense Robotics Lab, Dep. of Electrical and Electronic Engineering, Imperial College London.}%
}

\begin{document}

\maketitle
\thispagestyle{empty}
\pagestyle{empty}

\begin{abstract}
Most existing path planning methods optimize geometric feasibility or travel efficiency, implicitly assuming reliable robot localization. Although this assumption is mostly valid for robots in air, it often breaks down in underwater environments, where visual degradation, feature scarcity and turbidity can severely compromise localization. Therefore, path planning for underwater navigation should ideally be coupled with localization. This paper presents an uncertainty-guided local path planning method for underwater navigation which explicitly accounts for localization uncertainty. It adopts a Monte Carlo Tree Search-based planning framework to identify admissible paths, with an uncertainty-aware reward balancing goal progress and localization uncertainty. This allows the planner to actively seek ``perceptually-rich'' paths that preserve the reliability of the underlying visual localization. Extensive experiments, in both simulation and real-world environments, demonstrate that the proposed method significantly enhances the reliability and navigation success rate, and improves accuracy of visual localization compared to baseline planners in underwater conditions.
\end{abstract}
\section{Introduction}
Autonomous underwater vehicles (AUVs) are increasingly deployed for inspection and monitoring, where reliable autonomy requires not only a feasible path but also robust state estimation. Visual degradation, feature scarcity, and turbidity make underwater localization especially fragile \cite{rahman2022svin2,xu2025aqua}, and an aggressive or visually uninformative motion can quickly drive a vehicle toward pose drift or tracking failure before it reaches its goal. Therefore, local path planning is well positioned to mitigate this risk, yet most existing planners still treat reliable localization as a given rather than as a quantity the plan itself should protect.

Existing planners differ mainly in how they treat localization. Conventional geometric planners \cite{8758904} optimize collision avoidance and travel efficiency, but have no mechanism to avoid perceptually degraded regions. Next-best-view (NBV) planners \cite{banta2000next,bircher2016receding} select informative viewpoints to maximize reconstruction or exploration gain, yet still assume reliable localization. Perception-aware planners \cite{zhang2019beyond,zhou2021raptor} fold sensing quality into motion generation and favor trajectories that keep informative features in view, but they optimize proxies such as visibility or feature counts rather than the pose uncertainty of the robot. Belief-space planners \cite{bry2011rapidly,papachristos2017uncertainty} reason explicitly over the probability distribution of the robot state, but they either require prior knowledge of the environment or rely on a two-stage pipeline in which uncertainty is evaluated only on paths proposed by a geometric sampling stage. The final path is then limited by those candidates and can be suboptimal with respect to localization. These limitations are amplified underwater. Underwater perception-aware planners keep visual objectives in view \cite{xanthidis2021aquavis} or adapt the sensor heading \cite{willners2023adaptive}, while uncertainty-aware AUV planners penalize a virtual uncertainty map as a planning cost \cite{collado2024real,li2026variable}. These works confirm the value of considering perception and uncertainty in underwater planning, but they do not predict how a candidate motion will change the vehicle's pose covariance under the feature scarcity and attenuation of underwater imaging.

Monte Carlo Tree Search (MCTS) \cite{kocsis2006bandit,silver2010monte} offers a way to merge path generation and uncertainty evaluation into a single search, balancing exploration and exploitation within a finite budget. However, existing MCTS-based planners mainly target sampling efficiency and geometric exploration, rather than integrating visual perception and pose uncertainty into the search itself. To the best of our knowledge, no prior work integrates EKF-based pose covariance prediction and correction into MCTS for visual-inertial navigation planning.

\begin{figure*}[!t]
    \centering
    \includegraphics[width=1.0\textwidth]{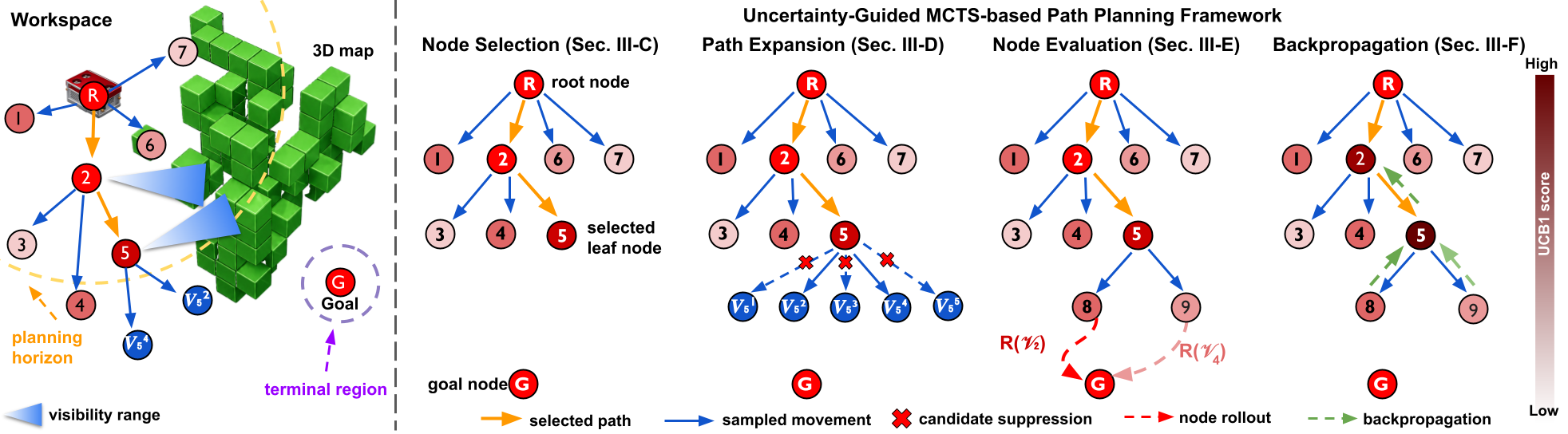}
     \caption{Overview of the proposed uncertainty-guided MCTS-based planner. Starting from the current robot pose, pose covariance, occupancy map, and local visual-feature map, the planner performs UCT-based node selection, path expansion, stochastic posterior pose covariance prediction, stochastic uncertainty-aware node evaluation, and backpropagation in each iteration. The candidate path with the highest average empirical reward is selected for execution.}
    \label{fig:mcts planning}
\end{figure*}

To address this gap, we propose a real-time uncertainty-guided local path planner for underwater visual-inertial navigation (Fig.~\ref{fig:mcts planning}). Candidate poses are generated and selected within an MCTS-based search, and each candidate is evaluated by a one-step EKF prediction and correction of its pose covariance using the current local feature map. The resulting uncertainty-aware reward balances goal-directed progress against the predicted posterior pose uncertainty, so that the planner actively seeks ``perceptually-rich'' paths that preserve the reliability of visual localization.

The main contributions of this paper are as follows:
\begin{enumerate}
    \item A unified, one-stage uncertainty-guided local path planner for underwater visual-inertial navigation, where localization uncertainty directly shapes how candidate paths are generated and selected, rather than being checked only on geometrically pre-generated paths.
    \item A stochastic uncertainty-aware node evaluation that replaces conventional MCTS rollout with a one-step prediction of the posterior pose covariance, using random subsets of the predicted visible features.
    \item An extensive evaluation in two simulated underwater scenarios, covering four tasks of increasing difficulty under four visibility levels, and in real-world pool experiments, together with ablation and reward-sensitivity studies.
\end{enumerate}

{
\section{Related Work}
\subsection{Perception-Aware Planning}

Perception-aware planning uses sensing quality to improve navigation robustness. Early NBV planners select informative viewpoints for 3D reconstruction \cite{banta2000next,isler2016information} and exploration \cite{bircher2016receding,zhou2021fuel,selin2019efficient,schmid2020efficient}, but they maximize reconstruction or exploration gain under the assumption of reliable localization. Closer to our goal, perception-aware planners favor trajectories that preserve informative observations. Zhang and Scaramuzza \cite{zhang2019beyond} proposed the Fisher Information Field to encode localization quality from visual features, and \cite{bartolomei2020perception} combined semantic segmentation, A* search and B-spline optimization to avoid texture-less areas. For aggressive flight, \cite{zhou2021raptor} used path-guided optimization with perception-aware re-planning, and \cite{falangapampc} proposed a perception-aware model predictive controller that keeps features near the image center. More recently, \cite{yu2025perception} combined frontier-based exploration and geometry-constrained sampling for UAV navigation in low-feature environments. These methods optimize visibility-based proxies, such as feature counts, information fields or feature positions in the image, rather than the predicted pose covariance of the robot.

\subsection{Belief-Space Planning}
Belief-space planning explicitly accounts for state uncertainty by reasoning over probability distributions of the robot state. \cite{bry2011rapidly} combined sampling-based planning with belief propagation, and \cite{patil2014gaussian} developed Gaussian belief-space trajectory optimization for perception-aware planning. For autonomous exploration, RHEM \cite{papachristos2017uncertainty} combined RRT with uncertainty propagation to improve both exploration and localization robustness in unknown environments. However, propagating future beliefs is computationally demanding when future observations depend on a partially known environment. Existing methods therefore typically assume prior knowledge of the environment \cite{bry2011rapidly,patil2014gaussian}, or decouple the problem into two stages, as in RHEM, which first generates candidate paths with RRT and then evaluates them by belief propagation. The final path is then constrained by the candidates of the first stage.

\subsection{MCTS-Based Planning}
MCTS is widely used in robotics because it balances exploration and exploitation through tree search and value estimation. UCT \cite{kocsis2006bandit} introduced bandit-based action selection, which was later extended to partially observable settings \cite{silver2010monte}. Recent surveys highlight MCTS-based forward search as a practical approach to POMDP planning \cite{lauri2022partially}, and \cite{dam2022monte} demonstrated its use for geometric planning under MDP and POMDP formulations. However, existing MCTS-based planners mainly focus on sampling efficiency and geometric exploration. To our knowledge, none uses the predicted visual-inertial pose covariance to evaluate nodes for navigation.

\subsection{Marine and Underwater Planning Under Uncertainty}

Marine robotics introduces additional planning challenges from limited observability and sparse perceptual information. On the perception side, AquaVis \cite{xanthidis2021aquavis} plans collision-free motions while maintaining observations of multiple visual objectives, and \cite{willners2023adaptive} adapts the sensor heading to improve feature tracking and localization. On the uncertainty side, \cite{pairet2018uncertainty} combined uncertainty-aware online mapping with probabilistically safe motion planning, and \cite{alam2021towards} formulated energy-aware AUV feedback planning under motion and sensor uncertainty in a goal-constrained belief space. \cite{collado2024real} proposed receding-horizon AUV planning with a virtual uncertainty map as the planning cost, which \cite{li2026variable} extended to a variable-resolution quadtree representation to reduce computational and storage cost. These works rely on visibility objectives, feedback policies over a belief space, or precomputed or virtual uncertainty maps, rather than predicting online how each candidate motion will affect the visual-inertial pose covariance.

Unlike the above methods, the proposed planner is one-stage and real-time. Candidate poses are generated, filtered and selected within a single MCTS search, and each candidate is evaluated by an EKF prediction and correction of its pose covariance using the current local feature map.

}

\section{Methodology}
\subsection{Problem Formulation}
\label{Problem Formulation}
We formulate the problem as uncertainty-guided local planning. The robot pose at planning step $i$ is represented by a Gaussian belief approximation $b_i(\boldsymbol{\xi}) \approx \mathcal{N}\!\left(\hat{\boldsymbol{\xi}}_i, \mathbf{\Sigma}_i \right),$ where $\hat{\boldsymbol{\xi}}_i = (\mathbf{p}_i,\phi_{i},\theta_{i},\psi_{i})$ is the estimated 6-DoF robot pose and $\mathbf{\Sigma}_i\in\mathbb{R}^{6\times6}$ is its 6-DoF posterior pose covariance. The planner additionally uses the occupancy map $\mathcal{M}$, consisting of cubic voxels $\mathit{m} \in \mathcal{M}$ with occupancy probability \cite{hornung2013octomap}, and local visual-feature map $\mathcal{F}_i$ for environmental and observation information.

Given an initial belief $b_0$ and a goal pose $\boldsymbol{\xi}_{g}$, the planner searches for an admissible path $\mathcal{\sigma} = \{ \boldsymbol{\xi}_{0}, \dots, \boldsymbol{\xi}_{i}, \dots, \boldsymbol{\xi}_{g} \}$ that drives the robot through workspace. To quantify localization uncertainty, we use the differential entropy of the 6-DoF pose estimate, consistent with the D-optimality criterion in \cite{carrillo2012comparison}:
\begin{equation}
    \mathit{H}(\boldsymbol{\xi}_i) = 3\ln(2\pi e) + \frac{1}{2}\ln\det\!\left(\mathbf{\Sigma}_{i}\right)
    \label{pose entropy definition}
\end{equation}
The planning objective is to minimize the expected pose differential entropy at the goal under the probability of future observations:
\begin{equation}
\mathcal{\sigma}^{*}
=
\arg\min_{\mathcal{\sigma}}
\mathbb{E}\!\left[
H(\boldsymbol{\xi}_{g})
\;\middle|\;
 b_0,\, \mathcal{\sigma},\, \boldsymbol{\xi}_{g}
\right].
\label{eq:objective_entropy}
\end{equation}
Thus, the planner explicitly trades off goal progress against the effect of future poses on localization quality.

\subsection{Uncertainty-Guided Search Tree}
\label{Forming Search Tree as Path Pose Belief}
The planning objective \eqref{eq:objective_entropy} is approximated by a search tree $\mathcal{T}=\{\mathcal{V},\mathcal{E}\}$ following the MCTS framework \cite{silver2010monte}, whose nodes $\mathcal{V}_{i}\in\mathcal{V}$ represent candidate poses together with the tree-search statistics, and whose edges in $\mathcal{E}$ store the body-frame motion increment used to reach a child node. Specifically, node $\mathcal{V}_{i}$ is defined as $ \mathcal{V}_{i} \;\triangleq\; \{ \mathbf{s}_{i}, \mathit{N}_{i}, \mathit{Q}_{i} \}$ where $\mathbf{s}_{i} \triangleq \{\boldsymbol{\xi}_{i}, \mathbf{\Sigma}_{i}^{-}\}$ stores the candidate pose and its predicted prior pose covariance, $\mathit{N}_{i}$ is the visit count, and $\mathit{Q}_{i}$ is the accumulated node reward. The posterior covariance $\mathbf{\Sigma}_{i}$ is computed temporarily during stochastic uncertainty-aware node evaluation described in Section \ref{Section:node eval}. For compactness, the set of child nodes of $\mathcal{V}_{i}$ is denoted by $\mathrm{Ch}(\mathcal{V}_{i})$, and its $j$th child node is written as $\mathcal{V}_{i}^{j}$ when the parent-child relation must be made explicit.

Starting from the root initialized at the robot state and covariance when planning is triggered, the proposed MCTS-based procedure iterates UCT node selection, path expansion, stochastic uncertainty-aware node evaluation, and reward backpropagation as illustrated in Fig.~\ref{fig:mcts planning}.

\subsection{Node Selection}
\label{Section:node selection}
At each iteration, the selection step chooses a leaf node for further operation. Starting from the root, unvisited child nodes are expanded before revisiting previously explored ones. For an already visited child $\mathcal{V}_{i}^j \in \mathrm{Ch}(\mathcal{V}_{i})$, the parent node computes its UCB1 score \cite{kocsis2006bandit} as
\begin{equation}
    \label{node score}
    \small
    UCB1(\mathcal{V}_{i}^j) = \frac{\mathit{Q}_{j}}{\mathit{N}_{j}} + \sqrt{\frac{2\times \ln{\mathit{N}_i}}{\mathit{N}_{j}}}
\end{equation}
which balances exploitation of high-reward nodes against exploration of infrequently visited nodes.
The first term is the average empirical reward of node $\mathcal{V}_{j}$, while the second term encourages exploration, where $\mathit{N}_{i}$ denotes the visit count of the parent node. Thus, nodes visited less frequently are more likely to be selected. The algorithm recursively selects the most promising child (with highest UCB1 score) until it reaches a node that is either unexpanded or not eligible for further branching, as illustrated in Fig.~\ref{fig:mcts planning}.

\subsection{Path Expansion}
\label{Section:path expansion}
\subsubsection{Expansion Condition}
After a leaf node is selected, the planner checks whether it is eligible for expansion by considering 1) if it remains within a finite planning horizon, and 2) it is still outside the terminal region defined by positional and orientational tolerances to $\boldsymbol{\xi}_{g}$. If so, new child nodes are generated and inserted into the tree. Otherwise, the selected node proceeds directly to node evaluation in Section \ref{Section:node eval}.

\subsubsection{Voxel-based Sampling}
\label{sec:voxel based expand}
If the selected leaf node is expandable, child pose candidates are sampled within a spherical horizon centered at the leaf node pose $\boldsymbol{\xi}_{i}$. Although localization uncertainty is represented over the full 6-DoF pose, the underwater vehicle is assumed to maintain stabilized roll and pitch during local navigation. Candidate motions are sampled in 4~DoF as $(\mathbf{p},\psi)$.

Given minimum and maximum movement radii determined by the robot motion limits, $\mathit{R}_{L}$ and $\mathit{R}_{H}$, the candidate position set $\mathcal{P}_{i}$ is constructed by enumerating voxel centers in the map $\mathcal{M}$:
\begin{equation}
    \mathcal{P}_{i} \,=\, \left\{\mathbf{c}(\mathit{m})\;\middle|\; \mathit{m}\in\mathcal{M},\; \mathit{R}_{L} \le \lVert \mathbf{c}(\mathit{m})-\mathbf{p}_{i} \rVert_2 \le \mathit{R}_{H}\right\}
\end{equation}
where $\mathbf{c}(\mathit{m})$ denotes the 3D coordinates of the center of voxel $\mathit{m}$. For each candidate, its yaw orientation is sampled from a defined resolution. Compared with continuous random sampling, voxel-based sampling provides more comprehensive coverage and a predictable number of candidates, while reducing computational cost.

\subsubsection{Candidate Suppression}
\label{sec:candidate suppression}
The voxel-based sampling step can generate many candidate poses, but not all of them are feasible. Therefore, we filter them before inserting candidates into the tree for subsequent evaluation, as illustrated in Fig.~\ref{fig:mcts planning}.
\paragraph{Collision Filter}
The candidates are selected if they are collision-free by sweeping a sphere of safety radius along the translation between $\mathbf{p}_{i}$ and a candidate's position.

\paragraph{Visibility Filter}
To reduce the risk of visual tracking failure, candidates predicted to observe too few visual features are discarded. Using the camera projection model and the  local feature map $\mathcal{F}_i$, we compute the visible feature set $\mathcal{F}_{vis}(\boldsymbol{\xi}_{j})$ for a candidate pose $\boldsymbol{\xi}_{j}$. A candidate is removed if its number of predicted observed features is less than a portion of its parent observed feature number: $\left|\mathcal{F}_{vis}(\boldsymbol{\xi}_{j})\right| < \mathit{\omega}_{vis} \cdot \left|\mathcal{F}_{vis}(\boldsymbol{\xi}_{i})\right|,$ where $\mathit{\omega}_{vis}$ is a predefined ratio threshold.

\subsection{Node Evaluation}
\label{Section:node eval}
Instead of rollout, a simulation process to terminal state, in conventional MCTS, we utilize a stochastic uncertainty-aware node evaluation to approximate the simulation process. Each selected node is evaluated through one-step pose covariance prediction and correction using the local map $\mathcal{F}_i$.

\subsubsection{Prior Pose Covariance Prediction}
\label{Section:Prior Pose Covariance Prediction}
A kinematic motion model is used to propagate the child-node prior covariance from the parent-node posterior covariance. Let $\mathbf{u}_{ij} \in \mathbb{R}^{6}$ denote the sampled motion increment from $\mathcal{V}_{i}$ to $\mathcal{V}_{j}$.
The motion model is written as $\boldsymbol{\xi}_{j} = f\!\left(\boldsymbol{\xi}_{i}, \mathbf{u}_{ij}\right)$,
and its Jacobian matrices for $\boldsymbol{\xi}_{i}$ and $\mathbf{u}_{ij}$ are $\mathbf{F}_{x} \triangleq \partial f / \partial \boldsymbol{\xi}$ and $\mathbf{F}_{u} \triangleq \partial f / \partial \mathbf{u}$.
Given the parent-node state $\mathbf{s}_{i} = [\boldsymbol{\xi}_{i},\, \hat{\mathbf{\Sigma}}_{i}^{-}]$, the child-node prior pose covariance is propagated as
\begin{equation}
\hat{\mathbf{\Sigma}}_{j}^{-} = \mathbf{F}_{x}\,\hat{\mathbf{\Sigma}}_{i}\,\mathbf{F}_{x}^{T} + \mathbf{F}_{u}\,\mathbf{\Sigma}_{u}\,\mathbf{F}_{u}^{T}.
\end{equation}
Here, $\mathbf{\Sigma}_{u}$ denotes the covariance of motion increment, and $\hat{\mathbf{\Sigma}}_{i}$ is parent node stochastic posterior pose covariance. Once computed, $\mathbf{\Sigma}_{j}^{-}$ is stored in child node state to avoid recomputation.

\subsubsection{Update for Posterior Distribution}
The proposed method uses the local map $\mathcal{F}_i$, which stores feature estimates ${}_{\mathtt{W}}\hat{\mathbf{p}}_{f}$ and their covariances $\mathbf{\Sigma}_{f}$. For each candidate pose $\boldsymbol{\xi}_{j}$, the visible feature set $\mathcal{F}_{\mathrm{vis}}(\boldsymbol{\xi}_{j})$ is predicted from $\mathcal{F}_i$. A random subset $\widetilde{\mathcal{F}}_{j} \subseteq\mathcal{F}_{\mathrm{vis}}(\boldsymbol{\xi}_{j})$ is sampled and used for posterior pose covariance correction, accounting for uncertain future feature availability, introducing stochasticity into the node evaluation. For the predicted image measurement $\mathbf{z}$ associated with the random visible feature subset, the camera measurement model is $\mathbf{z} = h\!\left(\boldsymbol{\xi}_{j}, \mathbf{p}_{f} \right)$ with Jacobian matrices $\mathbf{H}_{x} \triangleq \partial h / \partial \boldsymbol{\xi}$ and $\mathbf{H}_{p} \triangleq \partial h / \partial \mathbf{p}_{f}$.
To account for underwater attenuation and back-scatter, each point covariance is modeled according to the underwater attenuation model \cite{akkaynak2019sea}:
$$
\mathbf{\Sigma}_{f}^{\prime}
\triangleq
\mathbf{\Sigma}_{f}\,\exp\!\left(\eta z_{c}\right),
$$
where $\eta$ is a tunable attenuation parameter, and $z_{c}$ is the feature's camera-frame depth. Then, the posterior pose covariance is updated as
\begin{equation}
\label{eq:posterior_pose_cov_update}
\small
\begin{aligned}
\hat{\mathbf{\Sigma}}_{j}
&=
\hat{\mathbf{\Sigma}}_{j}^{-}
-
\hat{\mathbf{\Sigma}}_{j}^{-}\,\mathbf{H}_{x}^{\top}
\Bigl(
\mathbf{H}_{x}\,\hat{\mathbf{\Sigma}}_{j}^{-}\,\mathbf{H}_{x}^{\top}
+
\mathbf{H}_{p}\,\mathbf{\Sigma}_{f}^{\prime}\,\mathbf{H}_{p}^{\top}
+
\mathbf{R}_{z}
\Bigr)^{-1}
\mathbf{H}_{x}\,\hat{\mathbf{\Sigma}}_{j}^{-}
\end{aligned}
\end{equation}
with measurement noise covariance $\mathbf{R}_{z}$.

\subsubsection{Reward Function}
\label{sec:reward_fun}
After propagating the stochastic posterior pose covariance of a node, a reward is computed to guide the tree search. The accumulated reward directly affects the UCT-based node selection in Section~\ref{Section:node selection}. The reward consists of three terms that balance goal-directed progress, uncertainty reduction, and motion smoothness.
\begin{figure}[!t]
    \centering
    \includegraphics[width=0.65\linewidth]{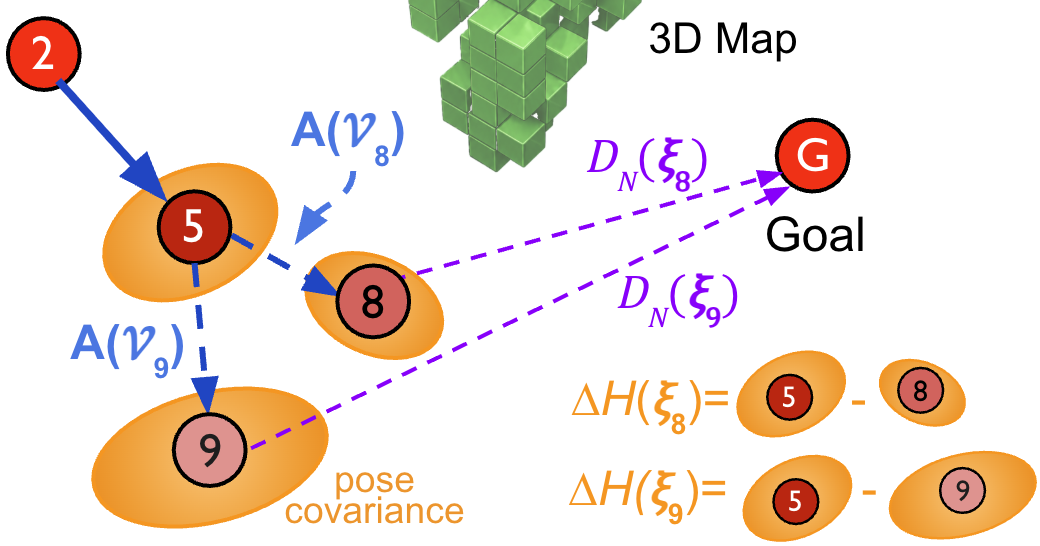}
    \caption{Components of the stochastic uncertainty-aware node-evaluation reward. The distance reward encourages progress toward the goal, the uncertainty reward favors candidates with greater predicted posterior entropy reduction, and the action reward encourages continuity between consecutive motion increments. The three normalized terms are combined using weights $w_D$, $w_H$, and $w_A$.}
    \label{fig: node reward function}
    \vspace{-2em}
\end{figure}

\paragraph{Normalized Distance Reward}
To encourage progress towards the goal, we use a normalized distance-to-goal reward:
\begin{equation}
    \mathit{D}_{N}(\boldsymbol{\xi}_{j}) =
    1  - \frac{\lVert\mathbf{p}_{j} - \mathbf{p}_{g} \rVert_2}{\lVert\mathbf{p}_{0} - \mathbf{p}_{g} \rVert_2} \in [0,1]
    \label{eq: normalized distance}
\end{equation}

\paragraph{Uncertainty Reward}
To favor poses with lower localization uncertainty, we reward the entropy reduction relative to the parent node using \eqref{pose entropy definition}. The information gain of a child node $\mathcal{V}_i^{j} \in \mathrm{Ch}(\mathcal{V}_{i})$, $\Delta\mathit{H}(\boldsymbol{\xi_i^{j}})$, and the normalized uncertainty reward , $\mathit{H}_{N}(\boldsymbol{\xi}_i^{j})$, are defined as
\begin{equation}
    \label{eq: definition of information gain}
    \Delta\mathit{H}(\boldsymbol{\xi_i^{j}}) = \mathit{H}(\boldsymbol{\xi_{i}}) - \mathit{H}(\boldsymbol{\xi_i^{j}})
\end{equation}
\begin{equation}
    \label{eq: uncertainty term}
    \mathit{H}_{N}(\boldsymbol{\xi}_i^{j}) = \frac{\Delta\mathit{H}(\boldsymbol{\xi}_i^{j})}{\Delta\mathit{H}_{max}} \in [0,1]
\end{equation}
where $\Delta\mathit{H}_{max} = \max_{\mathcal{V}_i^{k}\in\mathrm{Ch}(\mathcal{V}_{i})} \Delta\mathit{H}(\boldsymbol{\xi}_i^{k})$ is the maximum sibling information gain.

\paragraph{Action Reward}
To encourage smoother motion, we introduce a control reward based on the similarity between consecutive motion increments of the parent $\mathbf{u}_{i}$ and the child $\mathbf{u}_{ij}$, as
$\mathit{A}(\mathcal{V}_{j}) = \mathbf{u}_{ij}^{T}\mathbf{u}_{i} / (\lVert\mathbf{u}_{ij}\rVert_2 \lVert\mathbf{u}_{i}\rVert_2)$

\paragraph{Total Reward}
The final reward of node $\mathcal{V}_{j}$ is
\begin{equation}
\label{eq: reward function}
\mathit{R}(\mathcal{V}_{j}) =\mathit{w}_{D} \cdot \mathit{D}_{N}(\boldsymbol{\xi}_i^{j})
+ \mathit{w}_{H} \cdot \mathit{H}_{N}(\mathbf{\xi_{j}})
+ \mathit{w}_{A} \cdot \mathit{A}(\mathcal{V}_{j})
\end{equation}
where $w_{D}$, $w_{H}$ and $w_{A}$ are the corresponding weights. The weighted sum is used as a scalarization of three competing planning objectives. Each term is normalized before weighting so that the coefficients primarily control the relative importance of the objectives. The weights are selected as a practical operating trade-off. Their sensitivity is evaluated in Section~\ref{sec:reward_weight_sensitivity}.

\subsection{Backpropagation}
\label{Section:backpropagation}
In the backpropagation stage, the stochastic node reward is propagated from the evaluated leaf node to the root along the parent-child chain, as shown in Fig.~\ref{fig:mcts planning}. For each ancestor node $\mathcal{V}_{a}$ on the path from the evaluated node $\mathcal{V}_{j}$ to the root, the visit count is incremented and the accumulated reward is updated with a discount factor $\gamma \in (0,1]$ according to its graph distance $\ell(a,j)$ from the evaluated node:
\begin{equation}
\label{eq:parent_node_backpropagation}
\begin{aligned}
\mathit{N}_{a} &\leftarrow \mathit{N}_{a} + 1, \\
\mathit{Q}_{a} &\leftarrow \mathit{Q}_{a} + \gamma^{\ell(a,j)} \cdot \mathit{R}(\mathcal{V}_{j}).
\end{aligned}
\end{equation}
The updated statistics are then used in the next selection step.

\subsection{Re-Planning and Termination}
Re-planning is triggered when the robot reaches the last selected best child node along the selected path. Within each planning cycle, the tree search terminates when the confidence-bound stopping criterion is satisfied or when a planning time budget is reached. Following the LUCB-inspired criterion \cite{kalyanakrishnan2012pac}, early stopping is triggered when the lower confidence bound of one child node exceeds the upper confidence bound of any other child node by a margin in every level. Once the stopping criterion is satisfied, the best path of candidate poses is selected as the best child nodes with the highest empirical mean reward
\begin{equation}
\label{eq: node average value}
    \mathcal{V}^{*} = \arg\max_{\mathcal{V}_i^{j}\in\mathrm{Ch}(\mathcal{V}_{i})} \frac{\mathit{Q}_{j}}{\mathit{N}_{j}},
\end{equation}
and the corresponding poses $\boldsymbol{\xi}^{*}$ are passed to the downstream controller for execution.

\section{Experiment Results}
\subsection{Experiment Setup}
\subsubsection{System Implementation and Hardware Setups}
The proposed planning algorithm is designed to improve the robustness of underwater visual localization systems. For the experiments, OpenVINS \cite{geneva2020openvins} is chosen as a visual-inertial odometry (VIO) localization algorithm using a stereo camera and an Inertial Measurement Unit (IMU). It provides pose estimates and a local feature map, as well as corresponding covariances. In addition, a stereo matching node is called, initialized by a known Octomap, to update environment occupancy information to the proposed planner. All experiments run on a laptop with an AMD Ryzen~9 processor, 32~GB of RAM, and NVIDIA RTX~5070 Laptop GPU  under Ubuntu 24.04 and ROS Jazzy.

\subsubsection{Baseline Methods}
The proposed planner is compared with two baselines: Fast-Planner \cite{zhou2021raptor} and RHEM \cite{papachristos2017uncertainty}. Since the proposed method is integrated with the OpenVINS framework, both baselines are also integrated within OpenVINS to ensure consistent state estimation and a fair comparison. (a) Fast-Planner is originally designed for trajectory planning of aerial robots with kinodynamic constraints. To adapt it for underwater settings, where visual features tend to be sparse, the planning of the yaw orientation is refined by linear interpolation between the start and goal poses, rather than being aligned with the trajectory direction as in the original implementation. (b) RHEM is a two-stage planning algorithm which combines RRT-based planning with belief-space reasoning. Its first stage selects an exploration goal and generates a feasible path using RRT, while the second stage refines the path through belief-space propagation. For experiments, it is modified to plan paths to a given goal pose instead of its original exploration goal. As in Fast-Planner, yaw orientations along the selected RRT branch are refined by linear interpolation between the start and goal poses. The second-stage belief-space planning remains unchanged.

\subsubsection{Evaluation Metrics}
\begin{figure}[!t]
    \centering
    \includegraphics[width=1.0\linewidth]{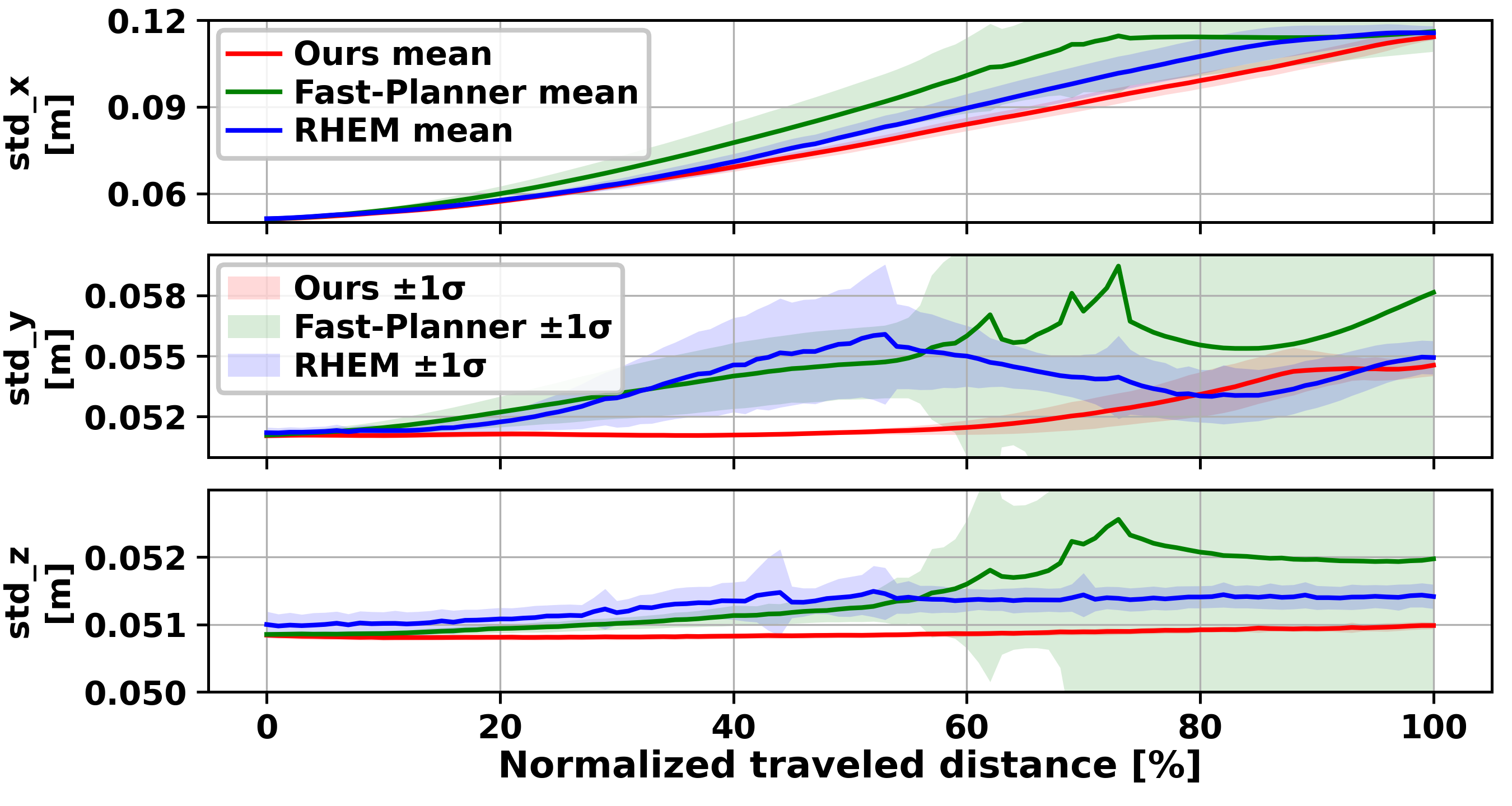}
    \caption{Position uncertainty of Task~1 mid-visibility experiment over successful runs. Solid curves show the mean positional standard deviation along normalized travel distance, and shaded regions indicate the corresponding $\pm1\sigma$ variation across runs.}
    \label{fig: shipwreck g1 avg std dev}
    \vspace{-1em}
\end{figure}

The planners are evaluated using three categories of metrics: (a) robustness is assessed using the success rate to reach a goal. Failure run is defined by collision, or VIO tracking lost where the translational error between the OpenVINS estimate and the ground truth exceeds 1~m in both simulation and real-world experiments; (b) localization uncertainty is quantified by the standard deviation of the OpenVINS estimated positions along navigation; (c) trajectory accuracy is evaluated by the average relative pose error (RPE) between the ground-truth trajectories and the OpenVINS estimated trajectories, across multiple runs using the RPG trajectory evaluation tool \cite{Zhang18iros}.
{
\subsection{Simulation Results}
\label{simulation experiment results}
\begin{figure}[!t]
    \centering
    \includegraphics[width=\linewidth]{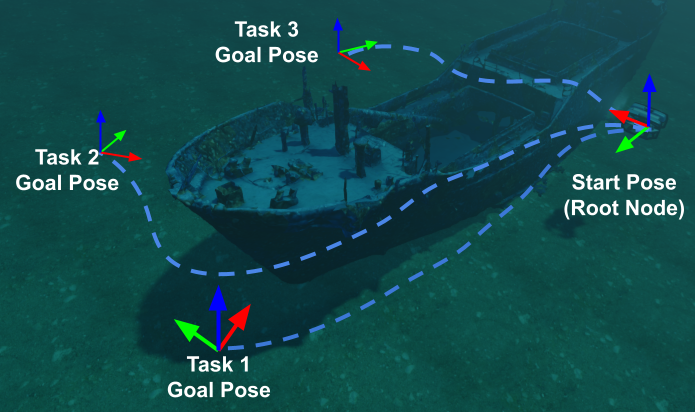}\\[2pt]
    \includegraphics[width=\linewidth]{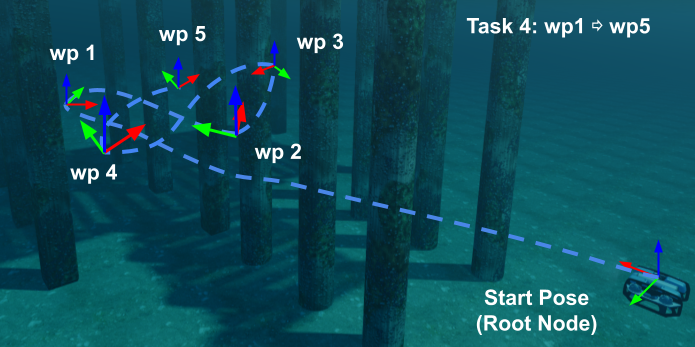}
    \caption{Stonefish simulation scenarios with the BlueROV2 Heavy model. Top: shipwreck scenario with goals for Tasks~1--3. Bottom: pier scenario with a 5-waypoint sequence for Task~4.}
    \label{fig: stonefish scenarios}
    \vspace{-2em}
\end{figure}

Simulation experiments are conducted in the Stonefish Environment \cite{stonefish}, using a shipwreck model and a pier model with BlueROV2 Heavy robot, as shown in Fig.~\ref{fig: stonefish scenarios}. The robot is tasked to plan a path to the goal pose of each task (for Tasks 1--3) or a path to a sequence of goal poses (Task 4) with different levels of difficulty. To evaluate the planners' performance over different underwater visibility conditions, each task is repeated with 4 different visibility conditions categorized into low, low-mid, mid and high visibility levels.

Table~\ref{tab: simulation_results} reports the success rate and RPE over 25 runs per task visibility condition. The proposed planner achieves the highest success rate and the lowest average RPE of translation and rotation among all the simulation experiments. The quantitative results show the proposed planner with the strongest robustness performance and lowest VIO drifting error during navigation. The average standard deviation of the OpenVINS position estimates of Task 1 in mid-visibility condition is shown in Figure~\ref{fig: shipwreck g1 avg std dev}, together with the corresponding $1\sigma$ statistical variation. The proposed planner maintains the lowest position standard deviation during most of the navigation progress, compared with other baselines.
}

\begin{table*}[!t]
    \centering
    \caption{Simulation Results over 25 Runs. SR: success rate (\%); Trans.\ and Rot.: translational RPE (\%) and rotational RPE (deg/m).}
    \label{tab: simulation_results}
    \setlength{\tabcolsep}{4pt}
    \renewcommand{\arraystretch}{1.05}
    \begin{tabular}{CL CCC CCC CCC CCC}
    \hline
         & & \multicolumn{3}{C}{Task 1 (Easy)} & \multicolumn{3}{C}{Task 2 (Moderate)} & \multicolumn{3}{C}{Task 3 (Difficult)} & \multicolumn{3}{C}{Task 4 (Difficult)} \\
    \cmidrule(lr){3-5}\cmidrule(lr){6-8}\cmidrule(lr){9-11}\cmidrule(lr){12-14}
    Visibility & Planner
         & SR $\uparrow$ & Trans. $\downarrow$ & Rot. $\downarrow$
         & SR $\uparrow$ & Trans. $\downarrow$ & Rot. $\downarrow$
         & SR $\uparrow$ & Trans. $\downarrow$ & Rot. $\downarrow$
         & SR $\uparrow$ & Trans. $\downarrow$ & Rot. $\downarrow$ \\
    \hline
    \multirow{3}{*}{Low}
         & Fast-Planner  & 64 & 3.858 & 0.981 & 52 & 4.384 & 0.882 & 4 & 8.638 & 1.021 & 44 & 2.747 & 0.524 \\
         & RHEM          & 56 & 3.927 & \best{0.794} & 36 & 6.363 & 0.878 & 36 & 7.693 & 1.106 & 28 & 2.554 & 0.471 \\
         & \textbf{Ours} & \best{92} & \best{3.666} & 0.815 & \best{88} & \best{3.114} & \best{0.765} & \best{76} & \best{4.421} & \best{0.918} & \best{60} & \best{2.018} & \best{0.451} \\
    \hdashline
    \multirow{3}{*}{Low-mid}
         & Fast-Planner  & \best{100} & 3.136 & 0.922 & 64 & 4.735 & 0.762 & 24 & 5.769 & 0.760 & 64 & 1.776 & 0.364 \\
         & RHEM          & 96 & 3.135 & 0.810 & 68 & 4.414 & 0.755 & 48 & 6.015 & 0.803 & 8 & 1.919 & 0.362 \\
         & \textbf{Ours} & \best{100} & \best{2.894} & \best{0.690} & \best{88} & \best{2.532} & \best{0.623} & \best{88} & \best{3.869} & \best{0.708} & \best{68} & \best{1.427} & \best{0.324} \\
    \hdashline
    \multirow{3}{*}{Mid}
         & Fast-Planner  & 96 & 2.685 & 0.696 & 72 & 3.514 & 0.675 & 24 & 7.651 & 0.911 & 56 & 1.429 & 0.302 \\
         & RHEM          & 80 & 2.762 & 0.639 & 84 & 3.145 & \best{0.545} & 52 & 6.019 & 0.850 & 36 & 2.095 & 0.300 \\
         & \textbf{Ours} & \best{100} & \best{2.160} & \best{0.537} & \best{96} & \best{1.949} & 0.554 & \best{84} & \best{3.052} & \best{0.677} & \best{88} & \best{0.996} & \best{0.251} \\
    \hdashline
    \multirow{3}{*}{High}
         & Fast-Planner  & 97 & 1.296 & 0.325 & 90 & 2.412 & 0.371 & 37 & 3.713 & 0.500 & 83 & 0.754 & 0.138 \\
         & RHEM          & \best{100} & 1.589 & 0.379 & 87 & 2.097 & 0.336 & 63 & 4.293 & 0.469 & 40 & 0.767 & \best{0.130} \\
         & \textbf{Ours} & \best{100} & \best{0.918} & \best{0.265} & \best{100} & \best{1.168} & \best{0.280} & \best{77} & \best{1.975} & \best{0.403} & \best{97} & \best{0.470} & 0.133 \\
    \hline
    \end{tabular}
    \vspace{-1em}
\end{table*}

\subsection{Real-World Evaluation}
\label{realworld experiment results}

\begin{figure}[!t]
    \centering
    \includegraphics[width=1.0\linewidth]{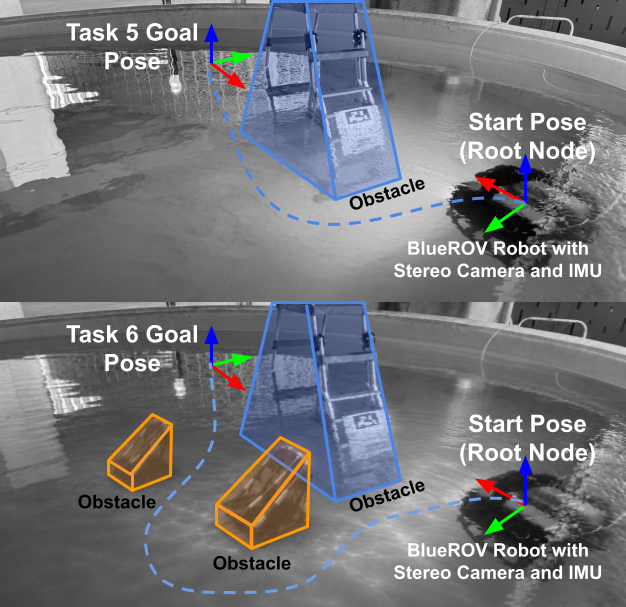}
    \caption{Real-world pool environment using a BlueROV robot and obstacles for Tasks~5 and~6.}
    \label{fig:real world experiment environment}
\end{figure}

For real-world experiment, a BlueROV Heavy is used as robot platform, together with mounted ZED~2i stereo camera to provide images and IMU measurements to OpenVINS in a frequency about 380 Hz for IMU readings and 15 Hz for images. Besides, ArduSub provides high-level robot control, while planning computation runs off-board on the surface laptop through a tether.

\begin{figure}[!t]
    \includegraphics[width=1.0\linewidth]{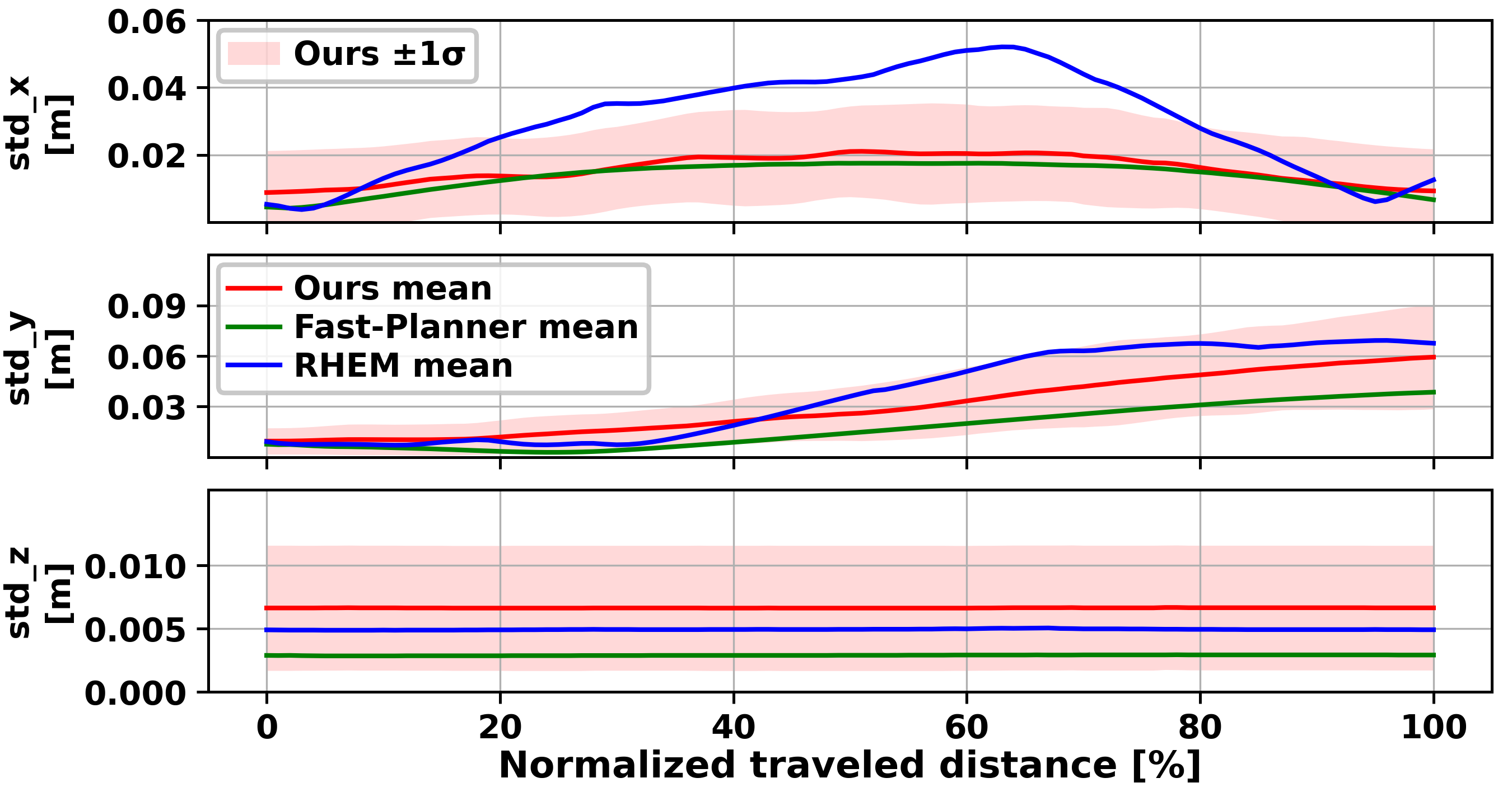}
    \caption{Position uncertainty in real-world Task~5 over 5 runs. Solid curves show the mean positional standard deviation along normalized travel distance, while shaded regions denote the corresponding $\pm1\sigma$ variation across runs.}
    \label{fig:task5_avg_std_compare}
\end{figure}

{Real-world experiments are conducted in a water pool with a diameter of 5~m and a water depth of 1.5~m where contains some obstacles, as shown in Fig.~\ref{fig:real world experiment environment}. The real-world experiments consist of 2 tasks. The robot navigates to the opposite side of the obstacle for Task 5, while travels through 2 obstacles during navigation in addition for Task 6. Each task is repeated for 5 times to evaluate planner's statistical performance, where ground-truth trajectories are provided by the Aqua-SLAM system \cite{xu2025aqua}.

Table~\ref{tab: realworld_results} summarizes navigation robustness and VIO trajectory accuracy over 5 runs of each real-world task. The proposed planner can provide the highest success rate and lowest average RPE of translation and rotation in both tasks. In Task 6, only the proposed planner is able to complete the task reliably, whereas both baselines fail in all trials. These results indicate that the proposed planner provides significantly improved robustness for VIO navigation reliability in real-world underwater conditions. Fig. \ref{fig:task5_avg_std_compare} shows the average standard deviation of the positions estimated by OpenVINS in Task 5, together with the corresponding $\pm 1\sigma$ variation. Unlike in simulation, where every run starts with the same VIO initialization process, the initial standard deviation of VIO position estimate varies among runs. Nevertheless, the proposed planner maintains a promising uncertainty of position estimation during navigation, which is close to Fast-Planner and significantly better than RHEM.}

\begin{table}[!t]
    \centering
    \caption{Real-world Results over 5 Runs. SR: success rate (\%); Trans.\ and Rot.: translational RPE (\%) and rotational RPE (deg/m).}
    \label{tab: realworld_results}
    \setlength{\tabcolsep}{3pt}
    \renewcommand{\arraystretch}{1.05}
    \footnotesize
    \begin{tabular}{LCCCCCC}
    \toprule
         & \multicolumn{3}{C}{Task 5} & \multicolumn{3}{C}{Task 6} \\
    \cmidrule(lr){2-4}\cmidrule(lr){5-7}
    Planner
         & SR $\uparrow$ & Trans. $\downarrow$ & Rot. $\downarrow$
         & SR $\uparrow$ & Trans. $\downarrow$ & Rot. $\downarrow$ \\
    \midrule
    Fast-Planner  & 20 & 2.600 & 1.388 & 0 & N/A & N/A \\
    RHEM          & 20 & 3.282 & 1.628 & 0 & N/A & N/A \\
    \textbf{Ours} & \best{100} & \best{2.201} & \best{1.353} & \best{80} & \best{2.914} & \best{1.869} \\
    \bottomrule
    \end{tabular}
\end{table}

\subsection{Case Study}
\subsubsection{Simulation Experiment Case}
\begin{figure}[!t]
    \centering
    \includegraphics[width=1.0\linewidth]{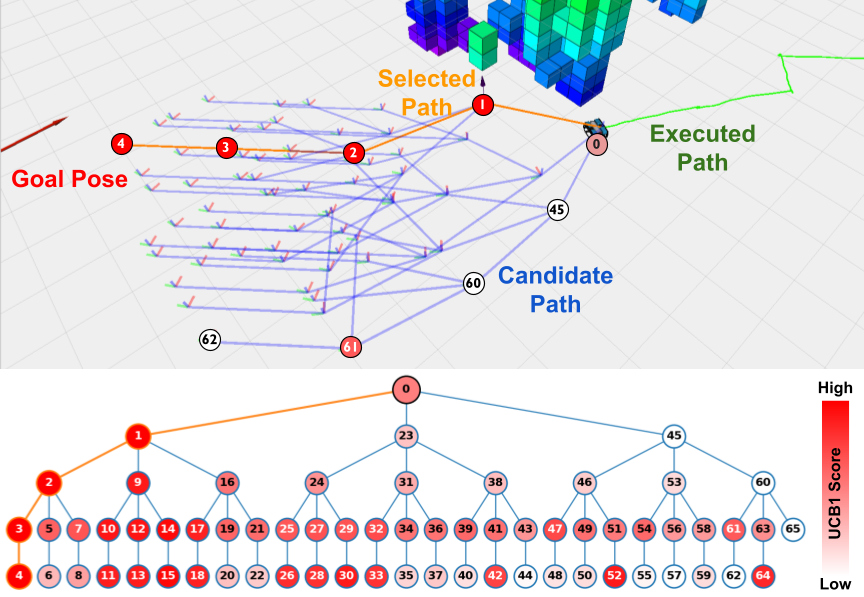}
    \caption{Example MCTS-based search in simulation Task~1. Top: candidate paths (blue) and the selected path (orange) in the workspace. Bottom: the corresponding search-tree structure with node-evaluation values. The selected branch progresses toward the goal while remaining near visually informative structure.}
    \label{fig:case study}
\end{figure}

Fig.~\ref{fig:case study} shows an example of the search tree and the corresponding selected path. The selected path (orange) remains goal-directed while keeping sufficient proximity to the structure to preserve observable features and low pose uncertainty. By contrast, candidate paths that move farther into feature-sparse regions lead to larger predicted uncertainty and lower reward.

\subsubsection{Real-world Experiment Case}
\begin{figure}[!t]
    \centering
    \includegraphics[width=1.0\linewidth]{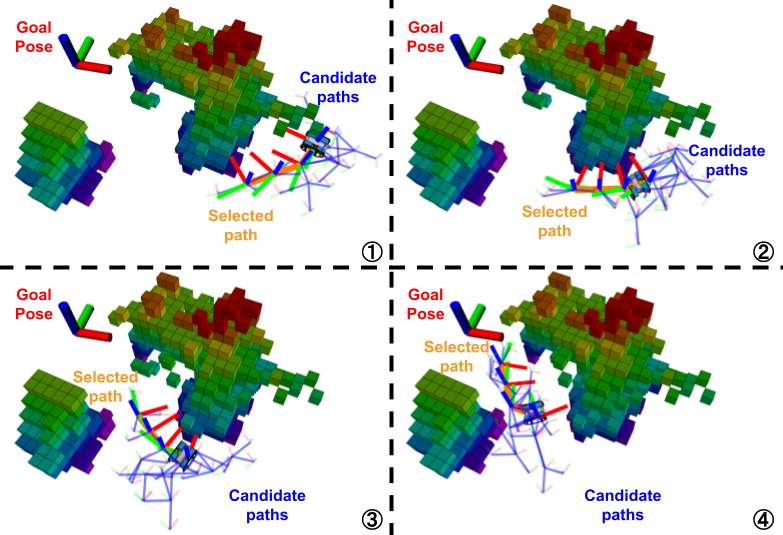}
    \caption{Example of proposed tree searches during real-world Task~6. Each panel shows the candidate search tree generated at a successive re-planning cycle; the selected path is highlighted in orange.}
    \label{fig:realworld replanning}
\end{figure}

Fig.~\ref{fig:realworld replanning} illustrates an example of real-time re-planning results during real-world navigation. The planned paths, highlighted in orange, show that the proposed method generates smooth, goal-directed motions while maintaining perception quality and low pose uncertainty. In this example, the planner guides the robot closer to nearby structures as this helps maintain lower pose covariance and more reliable visual localization, with collision avoidance guaranteed.

\subsection{Ablation Study}
\label{sec:ablation}
\subsubsection{Planner Component Ablation}
\label{sec:multi-res ablation}
{We evaluate UCT selection, and the two candidate filters in simulation Task~2 over 20 runs with default parameters. Re-planning time is measured for each planning cycle and reported as mean $\pm$ standard deviation. For the selection strategy, UCT is compared with Best First selection, which exploits the highest empirical-valued branch, and a random selection. Besides, the two candidate suppression filters are individually ignored to evaluate their respective contributions.

Table \ref{tab:ablation study} shows that Best First selection and random selection methods are less efficient as they degrade either success rate or navigation accuracy and increase planning time in average. The exploration component of UCT improves navigation robustness and navigation accuracy by allocating search effort to alternative branches rather than repeatedly favoring the currently highest-valued branch or a random branch. Also, the candidate filters are essential to the proposed planner. By removing any candidate filter, the success rate is substantially damaged due to VIO tracking loss or collision.}

\begin{table}[!t]
    \centering
    \caption{Ablation of planner components on simulation Task~2, mid visibility (20 runs). Trans.\ and Rot.: translational RPE (\%) and rotational RPE (deg/m), averaged over successful runs.}
    \label{tab:ablation study}
    \setlength{\tabcolsep}{3pt}
    \footnotesize
    \begin{tabular}{LCCCC}
    \toprule
    Variant
         & \shortstack{SR\\(\%) $\uparrow$}
         & \shortstack{Trans.\\(\%) $\downarrow$}
         & \shortstack{Rot.\\(deg/m) $\downarrow$}
         & \shortstack{Replan\\time (ms) $\downarrow$} \\
    \midrule
    \textbf{Ours} (UCT, both filters) & \best{95} & \best{1.98} & \best{0.552} & 368 $\pm$ 149 \\
    \hdashline
    Best-First selection  & \best{95} & 2.29 & 0.591 & 515 $\pm$ 432 \\
    Random selection      & 90 & 2.24 & 0.568 & 851 $\pm$ 234 \\
    \hdashline
    w/o visibility filter & 0  & N/A   & N/A    & 123 $\pm$ 185 \\
    w/o collision filter  & 0  & N/A   & N/A    & \best{110 $\pm$ 56} \\
    \bottomrule
    \end{tabular}
\end{table}

\subsubsection{Reward Weight Sensitivity}
\label{sec:reward_weight_sensitivity}
11 reward-weight configurations, including the default weights $(w_D,w_H,w_A)=(0.6,0.2,0.2)$, are evaluated over 20 runs in Task~2.

\begin{table}[!t]
    \centering
    \caption{Reward-weight sensitivity on simulation Task~2, mid visibility (20 runs per setting). Weights are $(w_D, w_H, w_A)$; the default is in bold. SR: success rate (\%); Trans.\ and Rot.: translational RPE (\%) and rotational RPE (deg/m), computed over 1\,m segments.}
    \label{tab:cov_v2_weight_sensitivity}
    \setlength{\tabcolsep}{3pt}
    \renewcommand{\arraystretch}{1.0}
    \footnotesize
    \begin{tabular}{CCCC|CCCC}
    \toprule
    Weights & SR$\uparrow$ & Trans.$\downarrow$ & Rot.$\downarrow$
      & Weights & SR$\uparrow$ & Trans.$\downarrow$ & Rot.$\downarrow$ \\
    \midrule
    \textbf{(0.6, 0.2, 0.2)} & 95 & 1.98 & 0.55 & (0.5, 0.2, 0.3) & 95 & 2.74 & 0.60 \\
    (0.6, 0.1, 0.3) & 95 & 2.25 & 0.56 & (0.4, 0.2, 0.4) & 90 & 2.10 & 0.51 \\
    (0.6, 0.3, 0.1) & 95 & 1.93 & 0.48 & (0.4, 0.4, 0.2) & 90 & 2.07 & \best{0.45} \\
    (0.6, 0.4, 0.0) & \best{100} & \best{1.70} & 0.50 & (0.2, 0.6, 0.2) & \best{100} & 1.94 & 0.49 \\
    (0.7, 0.2, 0.1) & 85 & 1.86 & 0.52 & (1.0, 0.0, 0.0) & 50 & 3.32 & 0.60 \\
    (0.7, 0.1, 0.2) & 95 & 2.70 & 0.60 & & & & \\
    \bottomrule
    \end{tabular}
\end{table}

Table~\ref{tab:cov_v2_weight_sensitivity} shows that the proposed planner is not sensitive to the reward weights near the default setting. The proposed uncertainty reward and action reward are necessary, as the success rate and localization accuracy are damaged when these rewards are omitted.

\section{Limitations and Conclusions}

This paper presented a real-time uncertainty-guided local path planning method for robust underwater navigation, while maintaining low pose uncertainty. The proposed one-stage receding-horizon planning strategy tightly couples an MCTS-based framework with EKF covariance prediction and correction to search for paths that support robust navigation and low localization error in challenging underwater environments. Simulation and real-world experiments demonstrated improved navigation robustness and localization accuracy compared with baseline planners. Though it has competitive performance, the proposed method remains conservative and has several limitations. First, the candidate sampling strategy and the re-planning mechanism could lead to local minima. Second, because the current implementation is coupled with a VIO system, the planner requires sufficient co-visible features and cannot intentionally sacrifice short-term feature visibility to reach a more favorable path. Future work will integrate the planner with an underwater SLAM system and investigate hierarchical planning to further improve planning efficiency and flexibility.

\bibliographystyle{IEEEtran}

\bibliography{references}
\end{document}